\documentclass{article}
\usepackage{acra}
\usepackage{amsmath}
\usepackage{amssymb}
\usepackage{booktabs}
\usepackage{multirow}
\usepackage{makecell}
\usepackage{tikz}
\usepackage{graphicx}
\usepackage{float}
\usepackage{url}
\usetikzlibrary{arrows.meta,backgrounds}

\title{Precision-Weighted Visual-Language Reranking for Visual Place Recognition: A Controlled Evaluation}
\author{
Azwad Raza Chowdhury\\
Victorian Institute of Technology\\
235 Queen Street, Melbourne, VIC 3000, Australia\\
az62255@student.vit.edu.au
}

\begin{document}

\maketitle

% ------------------------------------------------------------
% ABSTRACT Begin
\begin{abstract}
Visual-language fusion can improve visual place recognition (VPR), but
its benefit depends on the reliability of the visual and language
signals. We evaluate Precision-Weighted Fusion (PWF), a
source-calibrated reranking method that derives query-specific
visual-language weights from visual Statistical Uncertainty (SU) and an
analogous language uncertainty (LU) within the visual candidate set,
without learning a separate fusion network. Parameters are calibrated
only on MSLS-val and then frozen for evaluation on MSLS held-out,
AmsterTime, and Nordland-aligned using EigenPlaces and CosPlace
backbones.

PWF improves retrieval in selected settings but does not consistently
outperform source-tuned constant fusion or a tuned sigmoid-gated
baseline. A post-hoc target-oracle constant-weight envelope further
shows that most adaptive results can be matched or closely approached
by a dataset-specific constant weight. LU predicts language-ranking
error on AmsterTime and MSLS, whereas no corresponding association
remains on Nordland after candidate-set positive count is accounted for. Overall, the results do not establish a consistent advantage for
uncertainty-based adaptive weighting or the proposed LU statistic across the evaluated configurations.
\end{abstract}

% ------------------------------------------------------------
% INTRODUCTION Begin
\section{Introduction}

Visual place recognition (VPR) enables autonomous systems to recognise
previously visited locations and supports localisation, loop closure,
and image retrieval \cite{Lowry2016,Zaffar2021}. Despite substantial
progress, VPR remains challenging under viewpoint and appearance change,
seasonal variation, illumination change, and perceptual aliasing.
Learned global descriptors such as NetVLAD \cite{Arandjelovic2016},
CosPlace \cite{Berton2022}, and EigenPlaces \cite{Berton2023} have
strengthened visual retrieval, but visually similar yet geographically
distinct locations can still produce ambiguous candidate sets.

Language can provide complementary place information through scene
text, objects, landmarks, and broader semantic context. Recent
visual--language approaches show that such cues can assist localisation
\cite{Hong2019,Mirjalili2023}, while LaVPR demonstrates large-scale
language-assisted VPR and Adaptive Score Fusion (ADS), in which a learned
MLP predicts modality weights from visual and language features and
averages query and reference weights for each query--reference pair
\cite{Idan2026}. In contrast, PWF does not learn modality weights from
visual or language features and does not train a separate fusion network;
instead, it derives query-specific fusion weights directly from
retrieval-score distributions using visual and language uncertainty
statistics. This raises a complementary question:
\textit{can query-specific language influence be controlled using
retrieval-score structure, and does such adaptation provide an advantage
over simpler constant fusion?}

We investigate this question through \textbf{Precision-Weighted Fusion
(PWF)}, a source-calibrated reranking mechanism. PWF uses visual
Statistical Uncertainty (SU), derived from retrieval similarity-score
distributions \cite{Miller2026}, together with an analogous language
uncertainty (LU) computed over visually plausible candidates. These
quantities are mapped to positive variance proxies and used to derive a
query-specific visual--language fusion weight. Fusion is restricted to
a visually retrieved candidate set, allowing language to rerank plausible
visual matches rather than independently searching the full database.
No fusion-network parameters are learned; scalar design choices are
calibrated on an MSLS source split and subsequently frozen.

We evaluate PWF using \textbf{EigenPlaces and CosPlace} on MSLS
held-out, AmsterTime, and Nordland-aligned, using two visual backbones to
test whether the observed behaviour transfers across different visual
representations. Candidate-restricted visual--language reranking improves
retrieval in selected settings, but PWF does not consistently outperform
source-tuned constant fusion or a tuned sigmoid-gated baseline. An
exploratory target-oracle constant-weight analysis further shows that
most adaptive results can be matched or closely approached by an
appropriately selected dataset-level constant weight. Direct evaluation
of LU also reveals setting-dependent behaviour: higher LU predicts
language-ranking error on AmsterTime and MSLS for both backbones, whereas
no corresponding association remains on Nordland after candidate-set
positive count is accounted for. These results motivate a controlled
evaluation of score-distribution uncertainty rather than a claim of
universally superior adaptive fusion.

Our main contributions are:

\begin{itemize}
    \item We introduce PWF, a source-calibrated visual--language
    reranking method that derives query-specific fusion weights directly
    from visual and language score-distribution uncertainty without learning
    a separate fusion network.

    \item We evaluate PWF with two visual backbones across three
    VPR datasets, comparing it with visual-only retrieval, source-tuned
    constant fusion, uncertainty-based sigmoid gating, and component
    controls including SU-only weighting.

    \item We directly evaluate the incremental value and
    reliability of LU and use post-hoc diagnostic analyses to examine
    whether query-adaptive uncertainty weighting provides benefits beyond
    simpler constant fusion.
\end{itemize}

% ------------------------------------------------------------
% RELATED WORK Begin
\section{Related Work}

Visual place recognition is commonly formulated as an image-retrieval
problem and remains challenging under viewpoint, appearance,
illumination, and seasonal changes \cite{Lowry2016,Zaffar2021}. Learned
global descriptors such as NetVLAD \cite{Arandjelovic2016}, CosPlace
\cite{Berton2022}, and EigenPlaces \cite{Berton2023} have substantially
improved retrieval performance, while more recent approaches such as
MixVPR \cite{AliBey2023} and AnyLoc \cite{Keetha2024} investigate
stronger aggregation and foundation-model representations. Despite
these advances, visually similar locations can still produce ambiguous
candidate sets. Our work does not modify the visual representation;
instead, it studies whether language and retrieval-score uncertainty can
improve reranking of candidates produced by an existing visual
backbone.

Language and semantic information can provide complementary cues when
visual evidence alone is ambiguous. TextPlace exploits scene text for
place recognition and topological localisation \cite{Hong2019}, while
FM-Loc uses semantic object and room labels derived from foundation
models for localisation without task-specific fine-tuning
\cite{Mirjalili2023}. More recently, LaVPR introduces large-scale
natural-language descriptions for VPR and evaluates Adaptive Score
Fusion (ADS), in which a learned MLP predicts modality weights from
visual and language features and averages query and reference weights
for each query--reference pair \cite{Idan2026}. Consequently, adaptive
visual--language weighting itself is not the novelty of this work. Our
focus is instead on whether query-dependent fusion weights can be derived
directly from similarity-score distributions without learning a separate
fusion network, and whether such adaptation provides measurable benefit
over simpler constant fusion.

Uncertainty estimation provides a possible mechanism for controlling
multimodal influence. STUN estimates sample-wise VPR uncertainty through
teacher--student learning \cite{Cai2022}, whereas Miller et al.\ derive
Ratio Spread (RS), Similarity Distribution (SD), and Statistical
Uncertainty (SU) directly from retrieval-score distributions
\cite{Miller2026}. These statistics can be computed post-hoc without
modifying the underlying visual retriever. More broadly, probabilistic
robotics motivates weighting information according to estimated
reliability \cite{Thrun2005}. PWF applies this principle heuristically by
using visual SU and an analogous language-side score statistic to derive
query-specific fusion weights. However, these quantities are variance
proxies rather than calibrated probabilistic uncertainties. We therefore
treat both the value of adaptive weighting and the reliability of
language uncertainty as empirical questions rather than assumed
advantages.

% ------------------------------------------------------------
% METHOD Begin
\section{Method}

\subsection{Overview and Problem Formulation}

Let $\mathcal{Q}=\{q_i\}_{i=1}^{N}$ and
$\mathcal{D}=\{d_j\}_{j=1}^{M}$ denote the query and database image
sets. For query $q_i$ and database image $d_j$, let $v_{ij}$ and
$l_{ij}$ denote their visual and language similarities, respectively.

Precision-Weighted Fusion (PWF) first retrieves visually plausible
candidates, estimates visual and language score-distribution
uncertainty, and derives a query-specific visual--language fusion
weight. No fusion network is learned; scalar parameters are selected on
a source calibration split and then frozen.

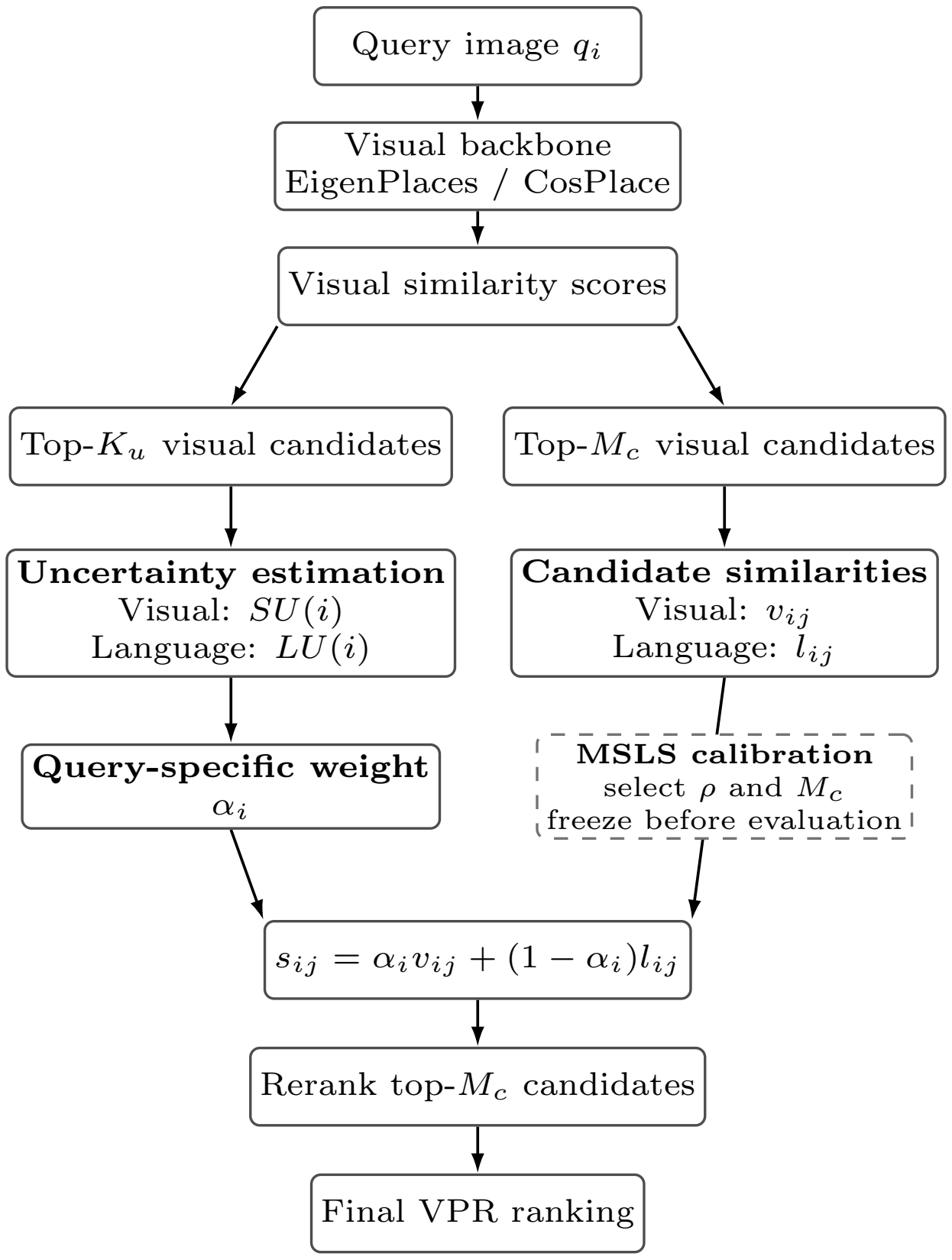
\begin{figure}[H]
\centering

\resizebox{0.95\columnwidth}{!}{%
\begin{tikzpicture}[
    box/.style={
        draw=black!70,
        rounded corners=2pt,
        align=center,
        minimum height=0.58cm,
        font=\scriptsize,
        fill=white,
        inner sep=2pt,
        line width=0.55pt
    },
    main/.style={
        box,
        minimum width=2.45cm
    },
    branch/.style={
        box,
        minimum width=2.65cm
    },
    arrow/.style={
        -{Latex[length=1.5mm,width=1.0mm]},
        line width=0.60pt
    }
]

% ------------------------------------------------
% NODES
% ------------------------------------------------

\node[main] (query) at (0,7.0)
    {Query image $q_i$};

\node[main] (backbone) at (0,6.1)
    {Visual backbone\\EigenPlaces / CosPlace};

\node[main] (vsim) at (0,5.2)
    {Visual similarity scores};

\node[branch] (topku) at (-1.85,4.0)
    {Top-$K_u$ visual candidates};

\node[branch] (topmc) at (1.85,4.0)
    {Top-$M_c$ visual candidates};

\node[
    branch,
    minimum height=0.95cm
] (unc) at (-1.85,2.75)
    {\textbf{Uncertainty estimation}\\
     Visual: $SU(i)$\\
     Language: $LU(i)$};

\node[
    branch,
    minimum height=0.95cm
] (cand) at (1.85,2.75)
    {\textbf{Candidate similarities}\\
     Visual: $v_{ij}$\\
     Language: $l_{ij}$};

\node[main] (alpha) at (-1.85,1.45)
    {\textbf{Query-specific weight}\\
     $\alpha_i$};

\node[
    box,
    dashed,
    draw=black!55,
    minimum width=2.65cm,
    font=\tiny
] (calib) at (1.85,1.45)
    {\textbf{MSLS calibration}\\
     select $\rho$ and $M_c$\\
     freeze before evaluation};

\node[
    main,
    minimum width=3.10cm
] (score) at (0,0.15)
    {$s_{ij}=\alpha_i v_{ij}+(1-\alpha_i)l_{ij}$};

\node[
    main,
    minimum width=2.75cm
] (rerank) at (0,-0.80)
    {Rerank top-$M_c$ candidates};

\node[main] (final) at (0,-1.75)
    {Final VPR ranking};

% ------------------------------------------------
% ARROWS — DRAWN BEHIND THE BOXES
% ------------------------------------------------

\begin{scope}[on background layer]

\draw[arrow]
    (query.south) -- (backbone.north);

\draw[arrow]
    (backbone.south) -- (vsim.north);

\draw[arrow]
    (vsim.south west) -- (topku.north);

\draw[arrow]
    (vsim.south east) -- (topmc.north);

\draw[arrow]
    (topku.south) -- (unc.north);

\draw[arrow]
    (topmc.south) -- (cand.north);

\draw[arrow]
    (unc.south) -- (alpha.north);

\draw[arrow]
    (alpha.south) -- (score.north west);

\draw[arrow]
    (cand.south) -- (score.north east);

\draw[arrow]
    (score.south) -- (rerank.north);

\draw[arrow]
    (rerank.south) -- (final.north);

\end{scope}

\end{tikzpicture}%
}

\caption{Overview of the proposed Precision-Weighted Fusion (PWF)
pipeline. The visual retriever provides top-$K_u$ candidates for SU/LU
estimation and top-$M_c$ candidates for reranking. The resulting
query-specific weight $\alpha_i$ fuses visual and language similarities,
while $\rho$ and $M_c$ are selected on the MSLS source calibration split
and frozen before evaluation.}

\label{fig:pipeline}
\end{figure}

Two sizes are used for different purposes. $K_u$ determines how many
visually retrieved scores are used to estimate uncertainty, whereas
$M_c$ determines how many visual candidates are reranked. These
parameters are independent, although both equal 10 in the final
configurations. Throughout, $\epsilon=10^{-9}$ is used for numerical
stability. Figure~\ref{fig:pipeline} summarises the complete PWF pipeline, from
visual candidate retrieval and score-distribution uncertainty estimation
to query-specific fusion and candidate reranking.

\subsection{Visual and Language Score-Distribution Uncertainty}

For query $q_i$, the globally highest $K_u$ visual similarities over
the full database are sorted in descending order:
\begin{equation}
\mathbf{v}_i=
[v_{i,1},v_{i,2},\ldots,v_{i,K_u}],
\qquad
v_{i,1}\geq v_{i,2}\geq\cdots\geq v_{i,K_u}.
\end{equation}

Following Miller et al.~\cite{Miller2026}, visual Ratio Spread (RS) and
Similarity Distribution (SD) are
\begin{equation}
RS_v(i)=
\frac{1}{K_u-1}
\sum_{k=2}^{K_u}
\frac{v_{i,k}}{v_{i,1}+\epsilon},
\end{equation}
and
\begin{equation}
SD_v(i)=
\frac{\operatorname{median}(\mathbf{v}_i)}
     {v_{i,1}+\epsilon}.
\end{equation}

Visual Statistical Uncertainty is
\begin{equation}
SU(i)=
\lambda RS_v(i)+(1-\lambda)SD_v(i).
\end{equation}

Higher $SU(i)$ indicates a flatter visual score distribution and weaker
separation between the leading candidate and nearby alternatives.

Language uncertainty is computed from the language similarities
associated with the same top-$K_u$ visually retrieved candidates.
After sorting these language scores in descending order,
\begin{equation}
\mathbf{l}_i=
[l_{i,1},l_{i,2},\ldots,l_{i,K_u}],
\qquad
l_{i,1}\geq l_{i,2}\geq\cdots\geq l_{i,K_u},
\end{equation}
we compute
\begin{equation}
RS_l(i)=
\frac{1}{K_u-1}
\sum_{k=2}^{K_u}
\frac{l_{i,k}}{l_{i,1}+\epsilon},
\end{equation}
\begin{equation}
SD_l(i)=
\frac{\operatorname{median}(\mathbf{l}_i)}
     {l_{i,1}+\epsilon},
\end{equation}
and
\begin{equation}
LU(i)=
\lambda RS_l(i)+(1-\lambda)SD_l(i).
\end{equation}

LU therefore measures language-score discriminativeness within the
visual candidate set rather than semantic or place correctness. Its
reliability is evaluated empirically rather than assumed.

\subsection{Normalisation and Precision-Weighted Fusion}

Because SU and LU may occupy different numerical ranges, they are
standardised as
\begin{equation}
\widehat{SU}(i)=
\frac{SU(i)-\mu_{SU}}
     {\sigma_{SU}+\epsilon},
\qquad
\widehat{LU}(i)=
\frac{LU(i)-\mu_{LU}}
     {\sigma_{LU}+\epsilon}.
\end{equation}

Here, $\mu_{SU}$ and $\sigma_{SU}$ denote the mean and standard
deviation of SU over the evaluated query split, while $\mu_{LU}$ and
$\sigma_{LU}$ denote the corresponding mean and standard deviation of LU.

For the reported experiments, these statistics are computed over the
evaluated query split using similarity scores only; no ground-truth
positives or retrieval outcomes are used. The procedure is therefore
unlabeled but transductive. For an online deployment, the corresponding
normalisation statistics would instead need to be fixed from a source
calibration set or maintained using running estimates, rather than
computed from the complete target query set.

The normalised values are mapped to positive variance proxies using
softplus:
\begin{equation}
\sigma_v^2(i)=
\operatorname{softplus}\!\left(\widehat{SU}(i)\right)+\epsilon,
\end{equation}
\begin{equation}
\sigma_l^2(i)=
\operatorname{softplus}\!\left(\widehat{LU}(i)\right)+\epsilon,
\end{equation}
where
\begin{equation}
\operatorname{softplus}(x)=\log(1+e^x).
\end{equation}

Softplus provides a monotonic positive mapping while avoiding the more
rapid growth of a direct exponential transformation. The resulting
quantities are heuristic variance proxies rather than calibrated
probabilistic variances.

The query-specific visual fusion weight is
\begin{equation}
\alpha_i=
\frac{\rho\,\sigma_l^2(i)}
{\sigma_v^2(i)+\rho\,\sigma_l^2(i)+\epsilon},
\end{equation}
where $\rho>0$ controls conservativeness toward the visual modality.
Larger language uncertainty generally increases visual reliance,
whereas comparatively larger visual uncertainty permits greater
language influence.

For candidate $d_j$, the fused similarity is
\begin{equation}
s_{ij}
=
\alpha_i v_{ij}
+
(1-\alpha_i)l_{ij}.
\end{equation}

The formulation is Bayesian-inspired rather than Bayesian-optimal:
$\sigma_v^2$ and $\sigma_l^2$ are score-derived variance proxies, and
independence between visual and language errors is not assumed.

\subsection{Candidate-Set Reranking}

Fusion is restricted to the top $M_c$ candidates returned by the visual
retriever:
\begin{equation}
\mathcal{C}_i=
\operatorname{Top}^{V}_{M_c}(q_i).
\end{equation}

Only candidates in $\mathcal{C}_i$ are reranked using $s_{ij}$; language
cannot introduce images outside this visual candidate pool. In both
final backbone configurations, $M_c=10$, so PWF preserves visual
top-10 membership and changes only the ordering. Consequently,
\begin{equation}
R@10_{\mathrm{PWF}}
=
R@10_{\mathrm{Visual}}
\end{equation}
by construction. The same invariant applies to other methods that
rerank the identical visual top-10 set.

\subsection{SU-Only Component}

To isolate visual-uncertainty weighting from query-specific LU, the
SU-only component retains the PWF formulation but fixes
\begin{equation}
\widehat{LU}(i)=0
\qquad \forall i.
\end{equation}

The language variance proxy is therefore constant:
\begin{equation}
\sigma_l^2=
\operatorname{softplus}(0)+\epsilon,
\end{equation}
while $\alpha_i$ varies only through visual SU. The SU-only versus full
PWF comparison therefore isolates the incremental contribution of
query-specific LU.

\subsection{Source Calibration}

Following the default configuration of Miller et al.~\cite{Miller2026},
we fix $K_u=10$ and $\lambda=0.5$, corresponding to equal weighting of
RS and SD. These quantities are not tuned in our experiments. The remaining PWF parameters,
$\rho$ and $M_c$, are selected using only the 222-query MSLS source
calibration subset.

Calibration maximises source-split R@1. When multiple configurations
tie, the smaller candidate pool $M_c$ is preferred, followed by the
smaller $\rho$. The search grids are reported in
Section~\ref{sec:experimental_setup}.

The selected configurations are
\begin{equation}
(\rho,M_c)=
\begin{cases}
(3,10), & \text{EigenPlaces},\\
(8,10), & \text{CosPlace}.
\end{cases}
\end{equation}

After calibration, all parameters are frozen before evaluation on MSLS
held-out, AmsterTime, and Nordland-aligned. No target-domain labels are
used for PWF parameter selection.

% ------------------------------------------------------------
% EXPERIMENTAL SETUP Begin
\section{Experimental Setup}
\label{sec:experimental_setup}

\subsection{Datasets and Representations}

We evaluate on MSLS-val \cite{Warburg2020}, AmsterTime
\cite{Yildiz2022}, and an aligned subset of the Nordland seasonal
traversal benchmark \cite{Olid2018}. MSLS-val contains 740 evaluation
queries and 18,871 database images. Using random seed 42, the query set
is divided into 222 source-calibration queries (30\%) and 518 held-out
queries (70\%). Only the calibration subset is used for parameter
selection. AmsterTime provides 1,231 independent evaluation queries.
Nordland-aligned contains 400 queries with corrected temporal alignment;
ground truth accepts matches within a $\pm25$ sampled-frame window and
therefore permits multiple valid positives per query. Because this aligned subset and matching tolerance differ from standard
Nordland evaluation protocols, the resulting Nordland recalls are used
for within-study method comparisons rather than direct comparison with
previously published benchmark values.

Two visual representations are evaluated: EigenPlaces ResNet-50
(2048-D) \cite{Berton2023} and CosPlace ResNet-18 (512-D)
\cite{Berton2022}. Visual descriptors are extracted from images resized to $320\times320$
pixels using the same fixed preprocessing throughout each evaluation
pipeline. The reported visual-only recalls therefore correspond to this
experimental configuration rather than an exact reproduction of the
original authors' benchmark settings.

MSLS and AmsterTime use language descriptions provided with the LaVPR
benchmark \cite{Idan2026}, whereas Nordland descriptions are generated
offline using \texttt{Salesforce/blip-image-captioning-base}
\cite{Li2022BLIP}. All descriptions are encoded using
\texttt{BAAI/bge-large-en-v1.5} \cite{Xiao2023BGE}, and cosine
similarity between normalised embeddings defines language similarity. The difference in caption provenance between Nordland and
the other datasets is a methodological asymmetry and is considered
explicitly in the limitations. Visual, language, and ground-truth matrices are fixed before fusion
evaluation and shared across all compared methods.

\subsection{Baselines and Source Calibration}

The primary evaluation compares Visual-only retrieval, source-tuned
constant fusion, SU-only weighting, full PWF, and a sigmoid-gated (SG)
uncertainty baseline. All fusion methods rerank visually retrieved
top-10 candidates.

Constant fusion uses
\begin{equation}
s_{ij}
=
\alpha v_{ij}
+
(1-\alpha)l_{ij},
\end{equation}
where $\alpha$ is selected using only the MSLS source-calibration
subset.

For SG, normalised visual uncertainty is converted to a preliminary
visual weight:
\begin{equation}
\widetilde{\alpha}_i
=
\sigma\!\left(
-\frac{\widehat{SU}(i)}{\tau}
\right),
\end{equation}
where $\sigma(\cdot)$ denotes the logistic sigmoid. A
language-discriminability filter suppresses language completely when
the standard deviation of the top-10 language similarities is below
$\theta$:
\begin{equation}
\alpha^{SG}_i
=
\begin{cases}
1,
&
\operatorname{std}(\mathbf{l}_i)<\theta,\\
\widetilde{\alpha}_i,
&
\text{otherwise}.
\end{cases}
\end{equation}

The corresponding SG score is
\begin{equation}
s^{SG}_{ij}
=
\alpha^{SG}_i v_{ij}
+
(1-\alpha^{SG}_i)l_{ij}.
\end{equation}

All tunable parameters are selected by maximising R@1 on the same
222-query MSLS calibration subset and are frozen before evaluation on
MSLS held-out, AmsterTime, and Nordland-aligned.

The PWF search grid is
\[
\begin{aligned}
\rho &\in \{1,1.5,2,3,4,6,8,10,\\
     &\qquad 12,16,20,30\},\\
M_c &\in \{10,20,50,100\}.
\end{aligned}
\]
with $K_u=10$ and $\lambda=0.5$ fixed as described in
Section~3. Constant fusion searches
\[
\alpha\in\{0,0.01,\ldots,1\},
\]
while SG searches
\[
\begin{aligned}
\tau &\in \{0.25,0.5,0.75,1,1.5,2,3,4\},\\
\theta &\in \{0,0.005,\ldots,0.12\}.
\end{aligned}
\]

The fine $\alpha$ and $\theta$ resolutions reduce dependence on an
arbitrary coarse discretisation. Because R@1 on the finite calibration
set is a step function, neighbouring parameter settings can produce
identical scores; deterministic tie-breaking is therefore used.

For PWF, ties are resolved by preferring the smaller candidate pool
$M_c$, followed by the smaller $\rho$. For constant fusion, ties are
resolved in favour of the larger $\alpha$, corresponding to greater
visual reliance. For SG, ties are resolved in favour of the larger
$\theta$, corresponding to more conservative language use, followed by
the $\tau$ value closest to 1.

The selected configurations are
\begin{equation}
\begin{array}{c|ccc}
\text{Backbone}
&
\text{PWF }(\rho,M_c)
&
\alpha_{\mathrm{const}}
&
(\tau,\theta)_{\mathrm{SG}}
\\
\hline
\text{EigenPlaces} & (3,10) & 0.84 & (1,0.085)\\
\text{CosPlace}    & (8,10) & 0.63 & (3,0.045)
\end{array}
\end{equation}

No MSLS held-out, AmsterTime, or Nordland-aligned labels are used for
source calibration. A single fixed 222-query MSLS calibration split is used for all source calibration in the primary analysis. As a robustness check for the EigenPlaces configuration, PWF calibration was evaluated across 20 30\% MSLS calibration splits, comprising the primary seed-42 split and 19 alternative splits, using the same search space and deterministic selection rule.

\subsection{Metrics and Statistical Testing}

Performance is reported using Recall@1, Recall@5, and Recall@10. A query
is correct at rank $K$ when at least one valid ground-truth positive
occurs within its top-$K$ retrieved results.

Because PWF, SU-only, SG, and constant top-10 fusion preserve the same
visual top-10 candidate membership, their R@10 values equal Visual-only
R@10 by construction. Comparisons between methods sharing this
candidate set are therefore not treated as independent R@10 hypothesis
tests.

Paired comparisons use 5,000 query-level bootstrap resamples with
random seed 42. We report percentage-point differences, 95\% paired
bootstrap confidence intervals, and two-sided bootstrap $p$-values.
Benjamini--Hochberg false-discovery-rate (BH-FDR) correction is applied
separately within each inferential family, with $q<0.05$ treated as
statistically significant.

The complete statistical audit comprises six inferential families.
Three originate from the earlier EigenPlaces analysis: a 27-test
main-performance family, a 21-test component family, and a 6-test
conditional-LU family. The legacy EigenPlaces analyses include an
unrestricted equal-weight full-database fusion baseline
(Fixed-FullDB), its candidate-restricted top-10 counterpart
(Fixed-Top10), and a logistic-regression reranker (LogReg). These
methods are retained in the repository for auditability but are not
treated as primary baselines in Table~\ref{tab:main_results}, which
instead emphasizes equally source-calibrated controls.

The later extensions are analysed separately: a 12-test EigenPlaces
fair-control family
($3$ datasets $\times$ $2$ metrics $\times$ $2$ tuned controls), an
18-test CosPlace control family
($3$ datasets $\times$ $2$ metrics $\times$ $3$ comparisons), and a
6-test CosPlace PWF-versus-SU-only family
($3$ datasets $\times$ $2$ metrics).

These later families address distinct inferential questions from the
earlier EigenPlaces analyses and are therefore reported separately.
Complete machine-readable results for all six families, including
non-significant comparisons, are archived in the public reproducibility
repository described in Section~4.5.

\subsection{Post-hoc Diagnostic Analyses}

Additional diagnostic analyses are used to interpret observed behaviour.
These include a target-oracle constant-$\alpha$ performance envelope,
distributions of query-specific fusion weights, direct LU
error-prediction analysis, and conditional LU analysis.

The target-oracle constant-weight envelope sweeps $\alpha$ separately
on each evaluation dataset and metric using target labels. It is
therefore not a deployable baseline and is used only to assess how much
of the observed adaptive performance could be reproduced by a
dataset-specific constant weight. The source-tuned constant baseline,
which uses the same MSLS-only calibration information as PWF, remains
the primary fair comparison for evaluating query-adaptive weighting.

For conditional LU analysis, candidate pools containing either zero or
ten valid positives are excluded because reranking is respectively
unable to recover a positive or unable to introduce an error. Language
error is defined as the highest-language-similarity candidate within
the visual top-10 not being a valid ground-truth positive.

Where multiple retained positive-count values are present, language
error is modelled using LU together with the number of valid positives
$k$ as a categorical covariate, $C(k)$. On AmsterTime, retained queries
have $k=1$ throughout, so no additional $k$ term is included. These post-hoc analyses are used to interpret observed behaviour.
The EigenPlaces conditional-LU tests constitute the separate six-test
BH-FDR family listed in Section~4.3, while the target-oracle,
fusion-weight-distribution, and remaining LU-validity analyses are
treated as exploratory diagnostics.

\subsection{Reproducibility}

Code, fixed configurations, dataset-preparation instructions,
calibration splits, and complete statistical outputs are available in
the public reproducibility repository at
\url{https://github.com/azuuuake/vpr-language-fusion-v2}.
The repository release corresponding to this submission is tagged
\texttt{reproducibility-v2}.

% ------------------------------------------------------------
% RESULT & DISCUSSION Begin
\section{Results and Discussion}

\subsection{Retrieval Performance}

Table~\ref{tab:main_results} reports candidate-restricted retrieval
performance for both visual backbones. PWF improves over Visual-only
retrieval in several settings, but the advantage is not consistent
against equally source-calibrated controls.

\begin{table*}[t]
\centering
\caption{Retrieval performance across visual backbones and datasets.}
\label{tab:main_results}
\small
\setlength{\tabcolsep}{4pt}
\renewcommand{\arraystretch}{1.05}

\begin{tabular}{llcccccccccc}
\toprule
\textbf{Backbone} & \textbf{Dataset} &
\multicolumn{2}{c}{\textbf{Visual}} &
\multicolumn{2}{c}{\textbf{Const}} &
\multicolumn{2}{c}{\textbf{SU-only}} &
\multicolumn{2}{c}{\textbf{PWF}} &
\multicolumn{2}{c}{\textbf{SG}} \\
\cmidrule(lr){3-4}
\cmidrule(lr){5-6}
\cmidrule(lr){7-8}
\cmidrule(lr){9-10}
\cmidrule(lr){11-12}

& &
\textbf{R@1} & \textbf{R@5} &
\textbf{R@1} & \textbf{R@5} &
\textbf{R@1} & \textbf{R@5} &
\textbf{R@1} & \textbf{R@5} &
\textbf{R@1} & \textbf{R@5} \\
\midrule

\multirow{3}{*}{EigenPlaces}
& AmsterTime
& 43.46 & 63.44
& 44.27 & 64.58
& \textbf{45.17} & 65.56
& 44.35 & \textbf{65.64}
& 43.30 & 63.44 \\

& MSLS
& 84.75 & 90.54
& 84.94 & 90.54
& \textbf{85.71} & \textbf{91.31}
& 85.33 & \textbf{91.31}
& 84.75 & 90.54 \\

& Nordland
& 52.75 & 76.25
& \textbf{53.00} & 76.00
& 50.75 & 78.00
& 50.50 & \textbf{78.75}
& 52.50 & 76.50 \\
\midrule

\multirow{3}{*}{CosPlace}
& AmsterTime
& 33.63 & 53.13
& \textbf{37.12} & \textbf{55.65}
& 35.26 & 54.18
& 35.58 & 54.75
& 35.91 & 55.56 \\

& MSLS
& 79.34 & 84.94
& \textbf{80.31} & 85.14
& 80.12 & 85.14
& 80.50 & 85.14
& 79.92 & \textbf{85.52} \\

& Nordland
& \textbf{56.75} & 81.50
& 54.00 & 82.00
& 56.25 & \textbf{82.50}
& 55.75 & 81.00
& 54.50 & 80.75 \\
\bottomrule
\end{tabular}

\vspace{2pt}
\parbox{\textwidth}{\scriptsize
\textit{Note.} Recall values are reported as percentages.
Const denotes source-tuned constant fusion, SU-only denotes the
visual-uncertainty-only component, PWF denotes full Precision-Weighted
Fusion, and SG denotes source-tuned sigmoid-gated fusion. Bold indicates
the best value within each backbone--dataset row for each metric.
}

\end{table*}

For EigenPlaces, PWF significantly exceeds the source-tuned constant
baseline at R@5 on AmsterTime
($+1.06$ percentage points, $q=0.032$) and Nordland
($+2.75$ points, $q=0.032$), and exceeds source-tuned SG on
AmsterTime R@5 ($+2.19$ points, $q=0.0048$). No EigenPlaces R@1
comparison against these tuned controls remains significant after
BH-FDR correction.

For CosPlace, PWF improves over Visual-only retrieval on AmsterTime at
R@1 ($+1.95$ points, $q=0.0072$) and R@5
($+1.62$ points, $q=0.0072$). However, it is significantly below the
source-tuned constant baseline on AmsterTime R@1
($-1.54$ points, $q=0.0144$). No other CosPlace comparison in this
family survives multiplicity correction. Thus, the benefit of adaptive
uncertainty weighting depends on backbone, dataset, and retrieval depth
rather than producing a consistent improvement. Even where statistically significant, the observed differences are
modest, generally on the order of 1-3 percentage points, so their
practical importance may depend on the requirements of the deployment
setting.

For EigenPlaces, calibration-split sensitivity was assessed across 20 30\%
MSLS calibration splits, comprising the primary seed-42 split and 19
alternative splits, using the same search space and deterministic selection
rule. Despite variation in the
selected hyperparameters, retrieval performance remained relatively
stable. Mean R@1 was $85.23 \pm 0.88\%$ on MSLS held-out,
$44.18 \pm 0.36\%$ on AmsterTime, and $50.14 \pm 1.29\%$ on Nordland.
The primary seed-42 results of 85.33\%, 44.35\%, and 50.50\%,
respectively, fell within these distributions. Nordland showed greater
sensitivity to source-split choice than AmsterTime.

\subsection{Does Query-Adaptive Weighting Outperform Constant Fusion?}

The source-tuned constant baseline provides the primary fair comparison
for query adaptivity because both it and PWF use only the same MSLS
calibration information before evaluation. Under this matched protocol,
PWF has selected R@5 advantages, but no consistent R@1 advantage across
datasets or backbones.

We additionally compute an exploratory target-oracle constant-weight
envelope by selecting the best constant $\alpha$ separately for each
target dataset and metric using target labels. This is not a deployable
baseline and does not constitute a fair replacement for the
source-calibrated comparison. Instead, it asks whether the performance
of an adaptive method could in principle be reproduced by a
dataset-specific constant.

Across the evaluated configurations, the target-oracle constant matches
or exceeds PWF in nearly all dataset-backbone-metric combinations.
For example, PWF is $0.73$ percentage points below the oracle on
EigenPlaces/AmsterTime R@1 and $1.87$ points below it on
CosPlace/AmsterTime R@5. The exception is EigenPlaces/Nordland R@5,
where PWF exceeds the oracle constant by $0.25$ points. These results
indicate that much of the observed adaptive performance can be
reproduced by a suitably chosen dataset-level constant, although such a
constant would require unavailable target labels.

The resulting weighting regimes also differ between backbones. Mean PWF
visual weights are approximately $0.71$--$0.72$ for EigenPlaces and
$0.85$--$0.86$ for CosPlace, indicating substantially more conservative
language use in the CosPlace configuration.

\subsection{Incremental Contribution of Language Uncertainty}

To isolate the value of query-specific LU, full PWF is compared with
the SU-only component while the candidate set and remaining formulation
are held fixed. For EigenPlaces, these comparisons form part of the earlier component
family; for CosPlace, they constitute the separate six-test
PWF-versus-SU-only family.

For EigenPlaces, the PWF-minus-SU-only R@5 differences are
$+0.08$, $0.00$, and $+0.75$ percentage points on AmsterTime, MSLS,
and Nordland, respectively; none remains significant after correction.
For CosPlace, the corresponding differences are $+0.57$, $0.00$, and
$-1.50$ points. Only the Nordland reduction remains significant
($q=0.031$).

These mixed signs do not support a consistent incremental advantage
from the proposed LU term. In particular, the significant CosPlace
Nordland reduction should not be interpreted as evidence that LU is
generally harmful, because the corresponding EigenPlaces effect is
positive but non-significant.

\subsection{Is LU a Valid Indicator of Language Reliability?}

We next test LU directly as a predictor of whether the
highest-language-similarity candidate within the visual top-10 is not a
valid positive. Table~\ref{tab:lu_validity} reports pooled AUROC and the
conditional odds ratio associated with a one-standard-deviation
increase in LU.

\begin{table}[t]
\centering
\caption{Language-uncertainty validity.}
\label{tab:lu_validity}
\footnotesize
\setlength{\tabcolsep}{3pt}
\renewcommand{\arraystretch}{1.05}

\begin{tabular}{llcc}
\toprule
\textbf{Backbone} & \textbf{Dataset} &
\makecell{\textbf{AUROC}\\\textbf{[95\% CI]}} &
\makecell{\textbf{OR}\\\textbf{[95\% CI]}} \\
\midrule

\multirow{3}{*}{EigenPlaces}
& AmsterTime & .642 [.602,.676] & 1.72 [1.47,2.02] \\
& MSLS       & .565 [.513,.618] & 2.13 [1.59,2.85] \\
& Nordland   & .541 [.485,.598] & 1.16 [.90,1.49] \\
\midrule

\multirow{3}{*}{CosPlace}
& AmsterTime & .662 [.624,.698] & 1.88 [1.56,2.28] \\
& MSLS       & .566 [.516,.618] & 1.99 [1.44,2.75] \\
& Nordland   & .396 [.340,.456] & .93 [.71,1.21] \\
\bottomrule
\end{tabular}

\vspace{2pt}
\parbox{\columnwidth}{\scriptsize
\textit{Note.} AUROC measures direct language-error prediction.
OR denotes the odds ratio per one-SD increase in LU from logistic
models controlling for candidate-set positive count $C(k)$ where
$k$ varies. For AmsterTime, all retained candidate pools have
$k=1$, so no additional $k$ term is included.
}

\end{table}

Higher LU is associated with greater language-ranking error on
AmsterTime and MSLS for both backbones: all four conditional odds ratios
exclude one. In contrast, neither Nordland odds ratio differs
significantly from one after accounting for candidate-set positive
count. The below-chance pooled AUROC observed for CosPlace/Nordland
therefore does not persist as evidence of a conditional LU--error
relationship.

Candidate composition is consequently one plausible contributor to the
apparent Nordland inversion, but it should not be treated as a complete
causal explanation. Nordland also differs in language provenance:
its descriptions are generated using BLIP, whereas MSLS and AmsterTime
use LaVPR-provided descriptions. Dataset domain and caption-generation
pipeline are therefore confounded. LU should accordingly be interpreted
as a score-distribution discriminativeness statistic rather than a
calibrated measure of semantic reliability.

\begin{figure*}[t]
    \centering
    \includegraphics[width=\textwidth]{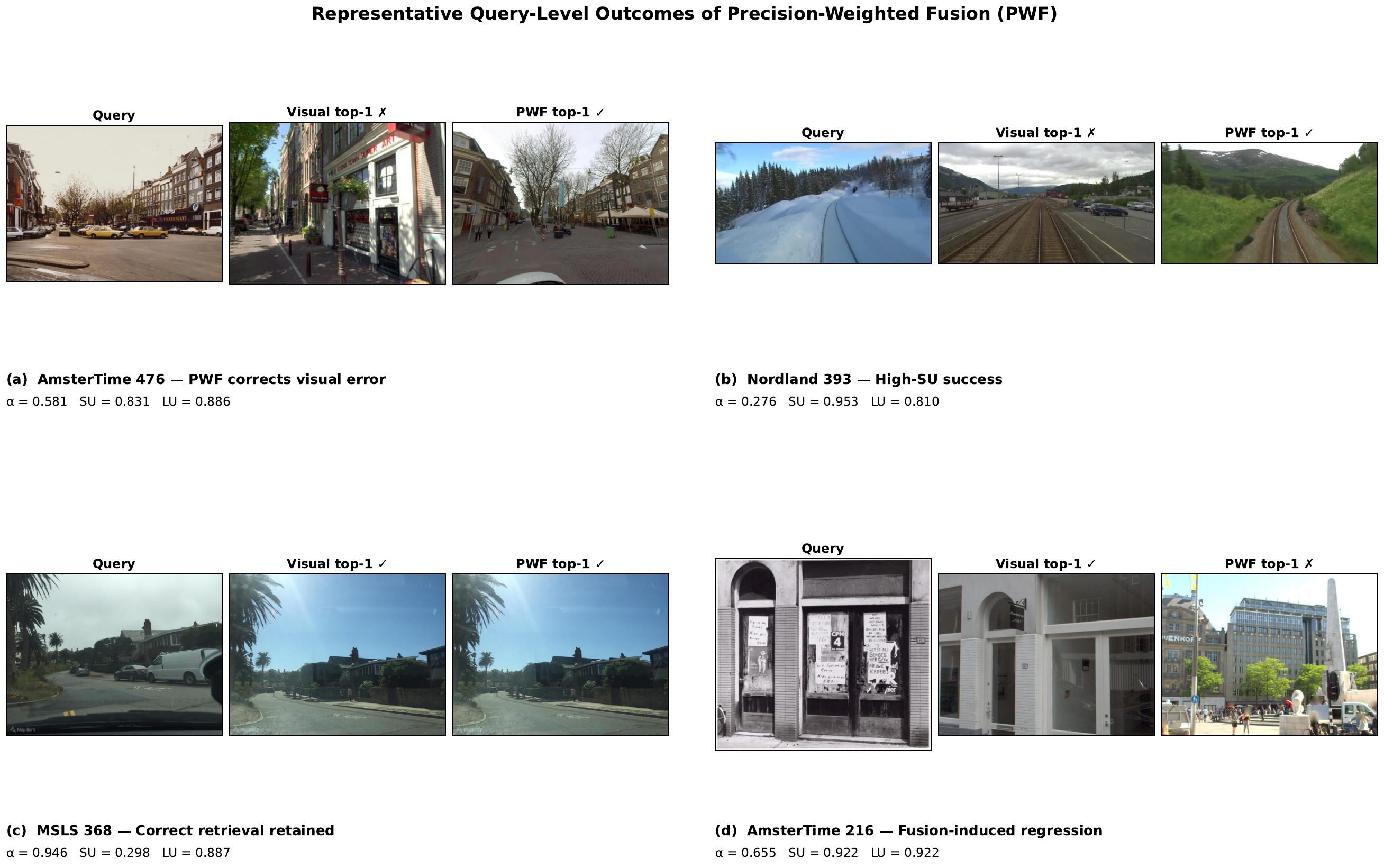}
    \caption{Representative EigenPlaces query-level reranking outcomes.
    Each panel shows the query image, the visual-only rank-1 retrieval,
    and the PWF rank-1 retrieval. A check mark indicates that the retrieved
    database image belongs to the query's valid positive set, while a cross
    indicates an incorrect retrieval. PWF corrects visual rank-1 errors in
    (a) AmsterTime and (b) Nordland, preserves an already correct retrieval
    in (c) MSLS, and introduces a regression in (d) AmsterTime. The reported
    $\alpha$ values are the query-specific visual fusion weights, while SU
    and LU denote visual and language score-distribution uncertainty,
    respectively.}
    \label{fig:qualitative}
\end{figure*}

\subsection{Qualitative Reranking Examples}

Figure~\ref{fig:qualitative} provides representative query-level examples
from the EigenPlaces configuration to illustrate how PWF changes the
ordering of visually retrieved candidates. Panels~(a) and~(b) show cases
in which PWF corrects an incorrect visual rank-1 retrieval on AmsterTime
and Nordland, respectively. The Nordland example has particularly high
visual uncertainty ($SU=0.953$), and PWF promotes a valid positive that
was already contained within the visual top-10 candidate set.

Panel~(c) shows an MSLS case in which the visual-only retrieval is already
correct and PWF preserves the same rank-1 database image. In contrast,
panel~(d) shows an AmsterTime regression in which a correct visual rank-1
retrieval is replaced by an incorrect candidate after fusion. These
examples demonstrate that query-specific fusion can both improve and
degrade individual rankings. They therefore complement the aggregate
results, which do not establish a uniform advantage for PWF over simpler
fusion strategies.

\subsection{Limitations}

The study evaluates two visual backbones, three datasets, and one
language-embedding pipeline, so the observed patterns should not be
interpreted as universal properties of visual-language VPR. PWF also
uses unlabeled query-split statistics for uncertainty normalisation,
which is transductive and would require calibration-set or running
statistics in strictly online deployment.

Nordland uses BLIP-generated descriptions whereas MSLS and AmsterTime
use LaVPR-provided descriptions, confounding dataset characteristics
with caption provenance. The target-oracle constant envelope uses target
labels and is therefore diagnostic rather than deployable. We do not directly reproduce LaVPR's learned ADS model, which uses a
separately trained fusion network and is not a matched score-level
source-calibrated control under our protocol. Accordingly, the present
experiments do not establish superiority or equivalence to ADS;
comparisons are limited to adaptive versus constant fusion under the
evaluated controls.

The six statistical families span the earlier EigenPlaces analysis and
later extensions. Although each family is corrected with
BH-FDR and complete machine-readable test outputs are archived in the
public reproducibility repository, this multi-family structure should
be considered when interpreting isolated significant results.

Finally, the primary configuration is selected from a single 222-query MSLS calibration split. A 20-split EigenPlaces sensitivity analysis showed relatively stable retrieval
performance, although the selected hyperparameters varied across calibration
splits and Nordland exhibited greater cross-domain variability than AmsterTime. Sensitivity to different calibration-set sizes was not evaluated and remains a subject for future work.

% ------------------------------------------------------------
% CONCLUSION Begin
\section{Conclusion}

This study presented Precision-Weighted Fusion (PWF), a
source-calibrated visual-language reranking method that derives
query-specific fusion weights from visual and language
score-distribution uncertainty. Across EigenPlaces and CosPlace on
MSLS, AmsterTime, and Nordland, PWF improved retrieval in selected
settings, particularly at R@5, but did not consistently outperform
equally source-calibrated constant fusion or sigmoid-gated uncertainty
weighting. A post-hoc target-oracle analysis further showed that much
of the observed adaptive performance could be matched or closely
approached by dataset-specific constant weighting, although such weights require target labels and are not deployable baselines.

The proposed language uncertainty statistic was informative on
AmsterTime and MSLS, where higher LU was associated with greater
language-ranking error, but this relationship did not persist on
Nordland after candidate-set positive count was accounted for. Thus,
retrieval-score structure can provide useful query-level diagnostic
information, but the present experiments do not establish a consistent
advantage for uncertainty-based adaptive fusion. More broadly, the
results highlight the importance of evaluating adaptive multimodal VPR
methods against equally calibrated simpler controls and across multiple
visual representations before attributing improvements to adaptivity
itself.

\section*{Acknowledgements}

OpenAI ChatGPT was used to assist with language refinement
of portions of this manuscript. The author reviewed and verified the
technical content, experimental results, statistical analyses, and
references.

\bibliography{references_acra}
\bibliographystyle{named}

\end{document}